\pdfoutput=1
\documentclass[letterpaper,journal]{IEEEtran}

\usepackage{cite}
\usepackage{amsmath}
\usepackage{amssymb}
\usepackage{amsfonts}
\usepackage{bm}
\usepackage{graphicx}
\usepackage{url}
\usepackage{textcomp}
\usepackage{xcolor}

\usepackage{booktabs}
\usepackage{algorithm}
\usepackage{algorithmic}
\usepackage[caption=false,font=footnotesize]{subfig}

\usepackage{amsthm}

\theoremstyle{plain}

\theoremstyle{definition}

\begin{document}

\title{Compositional Embodied World Models via Implicit Coupling}
\author{Shaopeng~Yi, Chunyan~Wang, and Wei~Dong%
\thanks{This work was supported by the National Natural Science Foundation of China under Grant 62373055. \emph{(Corresponding author: Chunyan Wang.)}}%
\thanks{Shaopeng Yi and Chunyan Wang are with the Beijing Institute of Technology, Zhuhai, Zhuhai 519088, China (e-mail: 3220255414@bit.edu.cn; chunyan.wang@bit.edu.cn).}%
\thanks{Wei Dong is with the Beijing Institute of Technology, Zhuhai, Zhuhai 519088, China, with the National Key Lab of Autonomous Intelligent Unmanned Systems, Beijing 100081, China, and with the School of AI, Beijing Institute of Technology, Beijing 100081, China (e-mail: dong@bit.edu.cn).}}

\markboth{}{}
\maketitle

\begin{abstract}
This paper proposes a compositional world modeling approach via differentiable implicit coupling. 
The proposed method consists of three parts: two world models trained independently, a six-dimensional spatial wrench interface designed, and a gradient-recomputation scheme to accelerate execution. 
First, an external payload response world model for the nominal robot model and a payload world model are trained in independent environments. 
Second, a six-dimensional spatial wrench interface is designed to connect the two world models via linearized implicit coupling with synchronized state updates. 
Third, a gradient-recomputation scheme is designed to accelerate execution by reconstructing the local derivative graph on demand.  
Finally, MuJoCo evaluations against baseline and comparative methods demonstrate zero-shot compositional stability.
\end{abstract}

\begin{IEEEkeywords}
World models, compositional dynamics, differentiable simulation, implicit coupling, multibody dynamics.
\end{IEEEkeywords}

\section{Introduction}\label{sec:introduction}
World models allow embodied agents to predict the future behavior before acting~\cite{planet, dreamer,dreamerv3}.   
World models learned for a particular robot and its operating conditions can encode useful motion knowledge, yet attaching a new dynamical object changes the system they must predict.    
Collecting more data, randomizing simulated conditions~\cite{randomization}, increasing model capacity, transferring pretrained representations or adapting online are possible strategies to address such changes.   
However, these strategies still incur additional data collection or retraining costs for each assembled system, motivating the reuse of independently learned dynamical entities across a physically meaningful interaction interface.

Existing research offers several foundational perspectives toward achieving modular and physically consistent dynamics composition.
Data-driven world models provide differentiable predictive representations and have enabled efficient behavior learning~\cite{dreamer,supermimic}. 
Modular dynamics and entity-centered models represent objects and relations explicitly~\cite{interaction,nri,cswm,gns}. 
Physics-informed modeling adds mechanical structure~\cite{delan}, while learned constraint solvers make numerical solution procedures part of prediction~\cite{constraintgn}. 
Differentiable simulation, equilibrium networks and partitioned co-simulation supply tools for propagating sensitivities and coordinating coupled computations~\cite{difftaichi,deq,cosimulation}. 
Collectively, these studies provide essential tools for modular modeling and differentiable sensitivity propagation.

However, composing independently learned dynamical entities introduces a challenge.  
Specifically, independently learned entities exhibit bidirectional dynamical coupling during physical interaction. 
Without a suitable coupling method, models trained in isolation fail to produce mutually consistent responses to bidirectional interaction. 
For example, both single-step explicit coupling and naive fixed-point iteration under strong feedback are prone to oscillatory or divergent rollouts.  
These are conditional failure modes rather than universal properties of explicit or iterative methods.  
Beyond stable forward prediction, a practical composition must also capture accurate physical sensitivities to inputs and system parameters. 
Failing to capture these response trends indicates an inaccurate interaction model and can mislead downstream planning and control.

The proposed approach, \emph{Compositional Embodied World Models via Implicit Coupling}, retains independently learned entity models and resolves their bidirectional interaction through a shared low-dimensional physical port.  
A frozen nominal robot model is augmented by an external-wrench response that vanishes exactly at zero wrench. 
A separate payload model predicts both its state and its reaction to mounting motion.  
Linearizing the bidirectional interaction map yields a small linear solve, whose solution is used to synchronously update the states of both entities.  
Gradient recomputation reconstructs the local derivative graph when needed while preserving dependence on the nominal robot prediction.  
This yields a differentiable composition without joint retraining of the constituent models.

Motivated by the above observations, this paper proposes a method to compose independently learned entity world models via differentiable implicit coupling. 
The main contributions are as follows:
\begin{enumerate}
	\item [1)]
	A compositional embodied modeling framework that combines a frozen robot predictor, a zero-wrench-preserving external response and an independently trained payload model through a common spatial interface.
	\item [2)]
	A differentiable, linearized implicit coupling procedure with synchronized state updates that enforces intra-step consistency while decoupling numerical solver errors from physical modeling errors.
	\item [3)]
	An efficient gradient-recomputation implementation that retains the full derivative of the implemented linearized update.
\end{enumerate}
The remainder of the paper is organized as follows. 
Section~\ref{sec:related} reviews prior work. Section~\ref{sec:problem} formulates the problem and introduces the preliminaries. 
Section~\ref{sec:entities} presents the independent entity-level world models. 
Section~\ref{sec:coupling} develops the linearized implicit coupling solver for bidirectional interaction.  Section~\ref{sec:recompute} derives the gradient-recomputation implementation for efficient differentiation. 
Finally, Section~\ref{sec:experiments} presents the simulation evaluations, followed by the conclusions in Section~\ref{sec:conclusion}.

\section{Related Work}\label{sec:related}
\subsection{World Models for Embodied Intelligence}
Learned dynamics support prediction, planning and behavior optimization.  
PlaNet learns latent transitions for online planning from images~\cite{planet}, whereas Dreamer optimizes behaviors through imagined latent trajectories~\cite{dreamer}.  
Later Dreamer results demonstrate a broad range of control tasks under a common learning procedure~\cite{dreamerv3}.  
These advances show that world models need not be restricted to a single narrowly tuned task.  
However, assembling independently trained physical entities remains a difficult problem, as their interaction changes both entities' motion within a single prediction interval.

SuperMimic applies differentiable world-model learning to humanoid motion tracking~\cite{supermimic}. 
The nominal robot predictor in this paper is obtained from the independent SuperMimic-Reproduced implementation~\cite{reproduction}, rather than trained as a contribution of this work. 
An external-wrench response predictor is trained to capture interaction-induced state corrections, enabling external-payload composition.
Accordingly, the experiments aim to evaluate prediction accuracy and physical sensitivities. 
Reference motions originate from LAFAN1~\cite{lafan}.

\subsection{Compositional Dynamics Models}
Interaction Networks factor prediction into objects and relations~\cite{interaction}. 
Neural Relational Inference explicitly infers an interaction graph alongside system dynamics~\cite{nri}. 
In visual domains, contrastively trained structured world models factorize observations into object-centric latent states~\cite{cswm}.
Graph-network simulators further exploit shared local computations for complex physical systems~\cite{gns}. 
These approaches establish strong precedents for structured learned dynamics and combinatorial reuse. 
Architectural factorization is nevertheless distinct from separately training a nominal robot, an external-wrench response model and a payload, then freezing all three before assembly.

Physics-informed models provide another form of structure.  
Deep Lagrangian Networks impose mechanical structure on learned equations~\cite{delan}.  
Constraint-based graph simulators predict states by solving a problem defined by learned constraints and can incorporate additional constraints at test time~\cite{constraintgn}.  
The payload model in this paper combines a specified mechanical prior with a learned residual, interacting across a six-dimensional spatial wrench interface.   

\subsection{Differentiable Simulation and Implicit Coupling}
Differentiable simulators, such as DiffTaichi~\cite{difftaichi}, expose analytical physical computations to gradient-based optimization, whereas MuJoCo~\cite{mujoco} serves strictly as our native physics and perturbation reference. 
Spatial-vector mechanics provides the wrench and frame-transform formalism used for multibody interaction~\cite{featherstone}.  
Partitioned co-simulation likewise studies how separately implemented subsystems exchange signals while maintaining coupled accuracy and stability~\cite{cosimulation}.  
In this study, however, the within-step consistency problem exists between frozen, learned discrete-time models whose interfaces also carry approximation error.

Deep equilibrium models differentiate directly through fixed-point equations~\cite{deq}.  
Modular implicit-differentiation frameworks decouple optimality conditions from the underlying solver~\cite{implicitdiff}.  
Both paradigms compute gradients at a converged nonlinear solution. 
By contrast, the proposed framework relies on a single-step linearized coupling update.  
Accordingly, it directly differentiates the executed linear solve while preserving the sensitivity of the input-dependent local Jacobian. 
To reduce computational overhead, gradient checkpointing trades intermediate-state storage for repeated evaluation~\cite{checkpointing}.
This work applies that principle to the linearized coupling solve while preserving input gradients through the frozen nominal model, as detailed in Section~\ref{sec:recompute}.

\section{Problem Formulation and Preliminaries}\label{sec:problem}

\begin{table}[t]
\caption{Principal notation and interface dimensions}
\label{tab:notation}
\centering
\begin{tabular}{lp{0.68\columnwidth}}
\toprule
Symbol & Meaning \\
\midrule
$s_G$ & Robot state: 71 stored, 70 local coordinates \\
$s_P$ & Payload angle and angular rate (2) \\
$a,\xi$ & Normalized robot action (29), context (33) \\
$\kappa$ & $(m,l,I_h,k_\theta,b_\theta)$, physical parameters (5) \\
$h,H$ & Control period (s), number of control steps \\
$W,w$ & Physical wrench (6), scaled wrench (6) \\
$S_W$ & Fixed wrench scaling matrix ($6\times6$) \\
$\Phi,\phi$ & Physical and dimensionless reaction maps \\
$J_p,J_s$ & Wrench-map Jacobians ($6\times6$) \\
$\mathcal A_G$ & Zero-wrench robot response (70) \\
$\mathcal E$ & Attachment-motion feature extractor \\
$G,P$ & Candidate robot and payload endpoints \\
$A_{\mathrm{lin}}$ & $I-J_s$, linear-system matrix \\
$C(x)$ & Dependent cache of 11 tensors \\
\bottomrule
\end{tabular}
\end{table}

\begin{figure*}[t]
\centering
\includegraphics[width=1\textwidth]{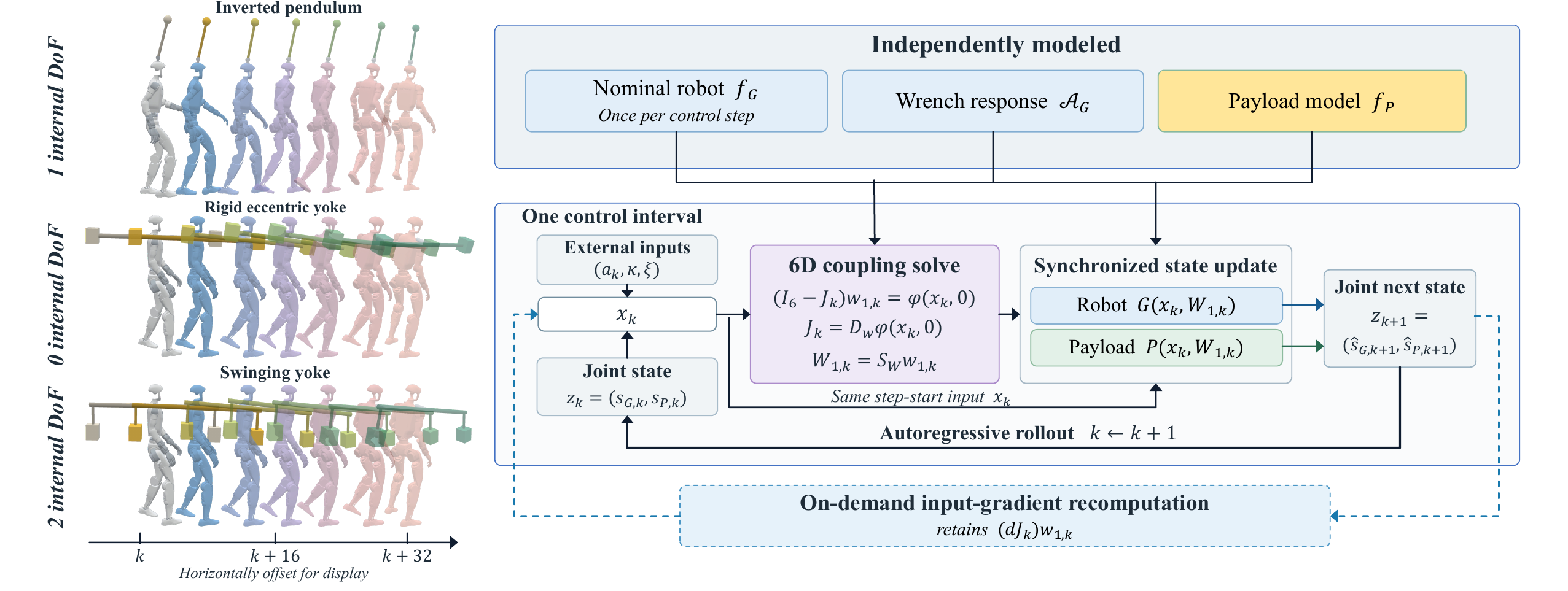}
\caption{Overview of Compositional Embodied World Models via Implicit Coupling. 
	\textbf{Left:} Illustrative 32-step rollouts of three single-port payloads on the same frozen robot base, horizontally offset from step $k$ to $k+32$ for display.
	\textbf{Right:} Independently modules are coupled within each step via a 6D linearized solve and synchronized state update. The linearized solve approximates intra-step consistency, and on-demand recomputation preserves input derivatives including $(dJ_k)w_{1,k}$ without updating model weights.}
\label{fig:framework}
\end{figure*}

\subsection{System Setup and Compositional Objective}
Consider a robot and a payload, both with a learned dynamics world model, but the models are not trained on one assembled system.  
The robot world model predicts nominal motion without the payload.  
A trained residual response model describes the influence of an external spatial wrench.  
The payload model predicts its own state and reaction wrench from the motion of the attachment frame.  
The aim is to compose these models into a differentiable predictor that solves the bidirectional dependence in one step(Fig.~\ref{fig:framework}).  
Table~\ref{tab:notation} summarizes the principal notation.

Let $s_G$, $s_P$, $a$, and $\xi$ denote the robot state, payload state, robot action, and robot domain context, respectively.  
The payload parameters are $\kappa=(m,l, I_h, k_\theta, b_\theta)$, denoting the mass, hinge-to-center-of-mass distance, transverse inertia about the hinge, torsional stiffness, and torsional damping.  
The units are kg, m, kg\,m$^2$, N\,m/rad, and N\,m\,s/rad.  
Collecting the current inputs as $x=(s_G,s_P,a,\kappa,\xi)$.  
Throughout a coupling solve, $x$ refers to the same control-step start.  
The control period is $h=0.02$~s, with four native simulation microsteps of $h_\mu=0.005$~s.  
A rollout horizon $H$ counts control intervals.

Over a single control interval, the frozen nominal robot world model $f_G$ predicts the unloaded next robot state as
\begin{equation}
	s_G^{\mathrm{nom}} = f_G(s_G, a; \xi), \label{eq:nominal}
\end{equation}
where $s_G$ is the step-start robot state, $s_G^{\mathrm{nom}}$ denotes the nominal (zero-external-wrench) next-state prediction, $a \in \mathbb{R}^{29}$ is the normalized actuator command, and $\xi \in \mathbb{R}^{33}$ is the robot context vector containing friction, 29 encoder biases, and a three-component center-of-mass offset.

Independently, the frozen payload world model $f_P$ maps the payload state, attachment motion, and payload parameters to the predicted next payload state and reaction wrench: 
\begin{equation} 
	(\hat{s}_P', \hat{W}) = f_P(s_P, u_{\mathrm{base}}, \kappa), \label{eq:payload-interface} 
\end{equation} 
where $s_P$ is the step-start payload state, $u_{\mathrm{base}}$ characterizes the attachment motion during the step, $\kappa$ denotes the payload physical parameters, $\hat{s}_P'$ is the predicted next payload state over the same interval, and $\hat{W}$ is the predicted payload-on-robot reaction wrench. 

\subsection{Manifold State Representation}
The G1 robot state can be described as
\begin{equation}
	s_G = (p, q, v, \omega_b, q_J, \dot{q}_J),
	\label{eq:robot-state}
\end{equation}
where $p, v \in \mathbb{R}^3$ denote the world-frame root position and linear velocity, $q \in \mathbb{S}^3$ is a scalar-first unit quaternion mapping body axes to world axes, $\omega_b \in \mathbb{R}^3$ is the root angular velocity expressed in root-body axes, $q_J, \dot{q}_J \in \mathbb{R}^{29}$ are the joint positions and velocities. 
Because $q$ and $-q$ represent the same rotation, $s_G$ has 71 stored entries but 70 local coordinates. 
The payload internal state $s_P \in \mathbb{R}^{2 n_p}$ collects the relative hinge angles and angular rates for $n_p$ internal degrees of freedom: 
$s_P$ is empty for the rigid eccentric yoke ($n_p = 0$), $s_P = (\theta, \dot{\theta}) \in \mathbb{R}^2$ for the inverted pendulum ($n_p = 1$), and $s_P = (\theta_f, \dot{\theta}_f, \theta_r, \dot{\theta}_r) \in \mathbb{R}^4$ for the swinging yoke ($n_p = 2$).

Let $R(q) \in SO(3)$ denote the rotation matrix of $q$, and let $\otimes$ denote quaternion multiplication. 
Define the quaternion exponential map $\operatorname{Exp}_q : \mathbb{R}^3 \to \mathbb{S}^3$ by
\begin{equation}
	\operatorname{Exp}_q(\varphi) =
	\begin{cases}
		\left(\cos\frac{\|\varphi\|}{2},\,
		\frac{\sin(\|\varphi\|/2)}{\|\varphi\|}\varphi\right), & \varphi \neq \mathbf{0}, \\
		(1,\, \mathbf{0}), & \varphi = \mathbf{0},
	\end{cases}
	\label{eq:quat-exp}
\end{equation}
The inverse $\operatorname{Log}_q : \mathbb{S}^3 \to \mathbb{R}^3$ maps a unit quaternion to its rotation vector with angle in $[0, \pi]$. On $SO(3)$, use the matrix exponential $\exp([\cdot]_\times)$ and logarithm $\log(\cdot)^\vee$, where $[\cdot]_\times : \mathbb{R}^3 \to \mathfrak{so}(3)$ forms a skew-symmetric matrix and $(\cdot)^\vee$ denotes its inverse.

Given a predicted robot state $\hat{s}$ and reference state $s$, the normalized robot error $e_G(\hat{s}, s) \in \mathbb{R}^{70}$ is defined as
\begin{equation}
	e_G(\hat{s}, s) = D_e^{-1}
	\begin{bmatrix}
		\hat{p} - p \\
		\operatorname{Log}_q(q^{-1} \otimes \hat{q}) \\
		\hat{v} - v \\
		\hat{\omega}_b - \omega_b \\
		\hat{q}_J - q_J \\
		\hat{\dot{q}}_J - \dot{q}_J
	\end{bmatrix},
	\label{eq:state-error}
\end{equation}
where $D_e \in \mathbb{R}^{70\times 70}$ is a diagonal scaling matrix assigning
scales of $(0.05, 0.1, 0.5, 1, 0.1, 2)$ to the six
state blocks in \eqref{eq:state-error}, respectively. The orientation error $\operatorname{Log}_q(q^{-1} \otimes \hat{q})$ is expressed in the reference root's body frame.

The external-response interface instead uses the unscaled physical state difference $d_w(\hat{s}, s) \in \mathbb{R}^{70}$, which replaces the orientation block in \eqref{eq:state-error} with the world-frame rotation difference $\operatorname{Log}_q(\hat{q} \otimes q^{-1})$ and omits $D_e^{-1}$.
For an increment $\delta \in \mathbb{R}^{70}$ ordered as in \eqref{eq:state-error} with world-frame orientation block $\delta_{\mathrm{rot},w} \in \mathbb{R}^3$, the correction operator $s \oplus_w \delta$ adds the translational, velocity, and joint components directly and updates orientation via left multiplication:
\begin{equation}
	q^+ = \operatorname{Exp}_q(\delta_{\mathrm{rot},w}) \otimes q.
	\label{eq:left-correction}
\end{equation}
Both $e_G$ and $d_w$ which is a local state difference subtract stored body-frame angular velocities without parallel transport.

\subsection{Spatial Interaction Interface}
Each payload attaches to the robot body at an attachment frame that shares the body orientation ($R_M = R_T$) and is displaced by a body-local offset $r_T \in \mathbb{R}^3$. 
Let $(p_T, R_T)$ and $(v_T, \omega_T)$ denote the body pose/attitude and linear/angular velocities in the world frame, respectively. 
The attachment frame then satisfies $\omega_M = \omega_T$ and
\begin{equation}
	p_M = p_T + R_T r_T, \qquad
	v_M = v_T + \omega_T \times (R_T r_T).
	\label{eq:mount}
\end{equation}
Across this interface, the six-dimensional spatial wrench
\begin{equation}
	W = [F^\top, \tau^\top]^\top \in \mathbb{R}^6
	\label{eq:wrench}
\end{equation}
collects the force $F \in \mathbb{R}^3$ and torque $\tau \in \mathbb{R}^3$ exerted by the payload on the robot. 

Given a source frame $(R_s, p_s)$ and a target frame $(R_t, p_t)$, the wrench transport operator $\mathcal{T}_{s\rightarrow t}$ maps a wrench $(F^s, \tau^s)$ into the target frame via
\begin{align}
	F^w &= R_s F^s, \nonumber\\
	F^t &= R_t^\top F^w, \nonumber\\
	\tau^t &= R_t^\top\left(R_s\tau^s + (p_s - p_t)\times F^w\right).
	\label{eq:wrench-transport}
\end{align}
Over each control interval, the interaction wrench target is defined as the average of four microstep-start wrench samples, each first transported to the control-step start frame $M_0$:
\begin{equation}
	W_t = \frac{1}{4}\sum_{j=0}^{3}\mathcal{T}_{M_j\rightarrow M_0}(W_{t,j}).
	\label{eq:mean-wrench}
\end{equation}
Accordingly, $W_t$ represents a mean wrench, and multiplying by $h$ yields the corresponding rectangular-rule impulse approximation.

For start attachment pose $(p_0,R_0)$, velocities $(v_0,\omega_0)$, and candidate endpoint quantities marked by subscript 1, the principal motion features are
\begin{align}
	f_0&=R_0^\top\left((v_1-v_0)/h-g^w\right),\nonumber\\
	\omega_0^0&=R_0^\top\omega_0,\qquad
	\alpha_0=R_0^\top(\omega_1-\omega_0)/h,\label{eq:base-features}
\end{align}
where $g^w=(0,0,-9.81)$~m/s$^2$. 
These are endpoint-derived specific force, initial angular velocity, and angular acceleration. 
The principal payload interface additionally includes $v_0^0=R_0^\top v_0$ and $g_0=R_0^\top g^w$, giving 15 base-motion inputs. A feature ablation adds
\begin{equation}
	d_p=R_0^\top(p_1-p_0-hv_0),\qquad d_R=\operatorname{Log}(R_0^\top R_1).\label{eq:endpoint-features}
\end{equation}
In particular, $d_p$ is a displacement correction. 
For numerical conditioning and network normalization, the dimensionless wrench $w = S_W^{-1}W$ can be defined by using a fixed diagonal scaling matrix $S_W \in \mathbb{R}^{6\times 6}$ carrying force and torque units.

\section{Independent Entity Modeling}\label{sec:entities}
\subsection{Nominal Robot World Model}
Adopting a pretrained nominal dynamics model $f_G$ (Model~A) from the SuperMimic reproduction~\cite{reproduction} without modifying its weights during composition. At each control step, the network maps heading-relative canonical robot state features, the normalized action $a$, and the normalized domain context $\xi$ to scaled velocity and displacement corrections $(\Delta v_h, \Delta\omega_b, \Delta\dot q_J, \Delta p_h, \Delta\theta_b, \Delta q_J)$.

Let $R_h \in SO(3)$ denote the current heading rotation. The nominal next state $s_G^{\mathrm{nom}} = (p', q', v', \omega_b', q_J', \dot q_J')$ is computed via the semi-implicit integration rule
\begin{align}
	v'&=v+R_h\Delta v_h,\qquad\omega_b'=\omega_b+\Delta\omega_b,\nonumber\\
	\dot q_J'&=\dot q_J+\Delta\dot q_J,\qquad p'=p+h v'+R_h\Delta p_h,\nonumber\\
	q'&=\operatorname{normalize}\!\left(q\otimes
	\operatorname{Exp}_q(h\omega_b'+\Delta\theta_b)\right),\nonumber\\
	q_J'&=q_J+h\dot q_J'+\Delta q_J.\label{eq:robot-integrate}
\end{align}
Thus, $f_G$ combines a semi-implicit constant-velocity update with learned velocity and displacement residuals. 
Note that the orientation update in \eqref{eq:robot-integrate} is body-referenced and right-multiplied, in contrast to the world-frame left-multiplied correction in \eqref{eq:left-correction}.

\subsection{Zero-Wrench Admittance Model}
An external-response module augments Model A without changing its weights. 
Its context $c\in\mathbb R^{115}$ concatenates canonical robot features, action, attachment position, a six-component attachment orientation representation, attachment linear velocity, and attachment angular velocity divided by two. 
A shared network $N_\eta:\mathbb R^{121}\rightarrow\mathbb R^{70}$ has two 128-unit SiLU layers and 41,158 parameters. 
Define
\begin{align}
 \mathcal A_G(c,W)&=D_e\left[N_\eta(c,S_W^{-1}W)-N_\eta(c,0)\right],\label{eq:admittance}\\
 G(x,W)&=s_G^{\mathrm{nom}}\oplus_w\mathcal A_G(c,W).\label{eq:forced-robot}
\end{align}
Because both evaluations share weights, $\mathcal{A}_G(c,\mathbf{0}) \equiv \mathbf{0}$ and $G(x,\mathbf{0}) = s_G^{\mathrm{nom}}$ hold by construction without a piecewise zero-wrench branch, preserving a smooth, generally nonzero local sensitivity at $W = \mathbf{0}$.

To isolate the effect of external wrenches from the nominal prediction error of Model~A, $\mathcal{A}_G$ is supervised by using paired simulator rollouts. 
Starting from the same initial state and executing the same action sequence, we record a forced trajectory $s_r^W$ (under applied wrenches) and an unforced baseline trajectory $s_r^0$ (under zero wrench). 
Under the same recorded actions and wrenches, roll out the corresponding forced and unforced model predictions, $\hat s_r^W$ and $\hat s_r^0$. 
Over a training horizon $k$, the loss matches the predicted wrench-induced state shift to the simulator shift:
\begin{equation}
	L_G^{(k)} =
	\left\langle\left[D_e^{-1}
	\left\{d_w(\hat s_r^W, \hat s_r^0) - d_w(s_r^W, s_r^0)\right\}\right]^2\right\rangle_m,
	\label{eq:admittance-loss}
\end{equation}
where $\langle\cdot\rangle_m$ averages the squared entries over all state dimensions and valid rollout steps up to horizon $k$ (excluding steps past episode resets). 
Accordingly, $L_G^{(1)}$ supervises the one-step wrench response from a shared state, whereas $k > 1$ supervises the multi-step divergence between the forced and unforced trajectories.

Directly fitting the residual between the ground-truth state $s_r^W$ and Model~A would mix external-wrench effects with nominal prediction error. 
To balance local one-step sensitivity against multi-step accuracy, the response network is trained with a multi-horizon objective:
\begin{equation}
	L_{\mathrm{anchor}} = \lambda_1 L_G^{(1)} + \lambda_8 L_G^{(8)} + \lambda_{16} L_G^{(16)},
	\label{eq:anchor}
\end{equation}
where $\lambda_1, \lambda_8, \lambda_{16} > 0$ are scalar weights balancing one-step and multi-step rollout fidelity, with $\lambda_1$ set via initial gradient-norm calibration.

\subsection{Payload Dynamics Model}
The compositional framework can fit any external payload that exposes a differentiable mapping of the form \eqref{eq:payload-interface}. 
Given the composite input $z_P = [s_P,\, u_{\mathrm{base}},\, \kappa]$, an analytical prior integrates the payload dynamics over the control microsteps, transports each microstep reaction to the control-step start frame, and averages them via \eqref{eq:mean-wrench} to yield $(s_{P,\mathrm{prior}}',\, W_{\mathrm{prior}})$. 
﻿
Learned dimensionless residual heads $r_s(z_P)$ and $r_W(z_P)$ then correct the prior outputs:
\begin{align}
	\hat{s}_P' &= s_{P,\mathrm{prior}}' + D_{r,s}\, r_s(z_P), \nonumber\\
	\hat{W} &= W_{\mathrm{prior}} + S_W\, r_W(z_P),
	\label{eq:payload-residual}
\end{align}
where $D_{r,s}$ is a fixed diagonal scaling matrix for the internal-state residuals. 
Specific payload instantiations, feature choices, and network dimensions are detailed in Section~\ref{sec:experiments}.

The payload residual network is trained in isolation by using prescribed moving-base excitations. 
With a fixed diagonal state-scaling matrix $D_P$, the payload parameters are optimized by minimizing the masked autoregressive loss
\begin{equation}
	L_P = \left\langle\left[D_P^{-1}(\hat{s}_P - s_P)\right]^2\right\rangle_m
	+ \left\langle\left[S_W^{-1}(\hat{W} - W)\right]^2\right\rangle_m,
	\label{eq:payload-loss}
\end{equation}
where $(s_P, W)$ denote the ground-truth payload states and reaction wrenches along the prescribed excitation trajectories.

\section{Implicit Differentiable Coupling}\label{sec:coupling}
\subsection{Bidirectional Interaction and Self-Consistency}
Within a single control step, the two world models are bidirectionally coupled.
Letting $\mathcal{E}$ denote the attachment-feature extraction operator, this feedback loop is written as
\begin{align}
	u(x,W) &= \mathcal{E}(s_G, G(x,W)), \nonumber\\
	(P(x,W), \Phi(x,W)) &= f_P(s_P, u(x,W), \kappa),
	\label{eq:feedback-map}
\end{align}
where both $P$ and $\Phi$ are evaluated from the same step-start state $x$.
Intra-step self-consistency requires the interaction wrench to satisfy the fixed-point condition
\begin{align}
	W^* &= \Phi(x, W^*), \nonumber\\
	(\hat{s}_G', \hat{s}_P') &= (G(x, W^*), P(x, W^*)),
	\label{eq:fixed-point}
\end{align}
which closes the discrete interaction interface. 
In dimensionless coordinates, the reaction map is $\phi(x, w) = S_W^{-1}\Phi(x, S_W w)$, whose Jacobian $D_w\phi = S_W^{-1}(D_W\Phi)S_W$ is similar to $D_W\Phi$ and thus preserves eigenvalues while scaling singular values and condition numbers.
﻿
Resolving \eqref{eq:fixed-point} via a single explicit exchange or naive fixed-point iteration can oscillate or diverge when the local feedback is non-contractive. 
To handle bidirectional coupling within a step, a linearized implicit coupling solve is introduced next.

\subsection{Linearized Implicit Coupling}
To approximate the fixed point \eqref{eq:fixed-point}, the interaction map can be linearized once around an operating point $W_0$. 
Letting $J_0 = D_W\Phi(x, W_0)$ and $\Delta W = W_1 - W_0$, a first-order expansion gives
\begin{equation}
	\Phi(x, W_0 + \Delta W) = \Phi(x, W_0) + J_0 \Delta W + R_2,
	\label{eq:taylor}
\end{equation}
where $R_2$ is the nonlinear remainder. 
Neglecting $R_2$ and enforcing consistency yields a single Newton step for $W - \Phi(x, W) = 0$:
\begin{equation}
	(I - J_0)\Delta W = \Phi(x, W_0) - W_0.
	\label{eq:s2-general}
\end{equation}
Evaluating this step at $W_0 = 0$ gives
\begin{equation}
	(I - J_0)W_1 = \Phi(x, 0).
	\label{eq:s2-physical}
\end{equation}
In practice, the solve is carried out in the dimensionless coordinates $w = S_W^{-1}W$ via the $6\times 6$ linear system
\begin{align}
	b &= \phi(x, 0), \qquad J = D_w\phi(x, 0), \nonumber\\
	A_{\mathrm{lin}} &= I - J, \qquad A_{\mathrm{lin}} w_1 = b,
	\label{eq:s2-scaled}
\end{align}
which is solved directly without forming an explicit matrix inverse, yielding the physical wrench $W_1 = S_W w_1$.

This single-step solve requires $A_{\mathrm{lin}}$ to be nonsingular and well-conditioned, since small singular values can amplify errors in the learned reaction map. 
Because neglecting $R_2$ leaves a nonzero linearization remainder in general, synchronized state updates and explicitly separate linear-solve, linearization, and physical modeling errors are next to be addressed.

\subsection{Synchronous State Update}
After solving \eqref{eq:s2-scaled} for $w_1$, both entity outputs are reevaluated from the same step-start input $x$ using the physical wrench
$W_1 = S_W w_1$:
\begin{align}
	\hat s_G' &= G(x, S_W w_1), \nonumber\\
	(\hat s_P', W_{\mathrm{check}}) &=
	f_P\!\left(s_P, \mathcal{E}(s_G, \hat s_G'), \kappa\right).
	\label{eq:synchronous}
\end{align}
This synchronized evaluation does not advance an additional control interval; the robot update retains $S_W w_1$, while the reevaluated reaction $W_{\mathrm{check}}$ measures the remaining intra-step inconsistency.
﻿
To separate numerical solve error from linearization error, the dimensionless residuals is defined as
\begin{align}
	r_{\mathrm{lin}} &= (I-J)w_1 - b, \nonumber\\
	r_{\mathrm{nl}} &= \phi(x, w_1) - w_1, \nonumber\\
	r_T &= \phi(x, w_1) - (b + J w_1).
	\label{eq:residuals}
\end{align}
Direct subtraction yields $r_{\mathrm{nl}} = r_T - r_{\mathrm{lin}}$. 
Thus, a negligible linear residual $r_{\mathrm{lin}}$ paired with a nonzero nonlinear residual $r_{\mathrm{nl}}$ isolates the Taylor remainder $r_T$ of the single-step linearization. 
Algorithm~\ref{alg:forward} summarizes the pullback procedure.

\begin{algorithm}[t]
	\caption{Synchronized Linearized Coupling Step}
	\label{alg:forward}
	\begin{algorithmic}[1]
		\REQUIRE Step-start input $x=(s_G,s_P,a,\kappa,\xi)$ and frozen models $f_G$, $\mathcal{A}_G$, $f_P$
		\STATE Compute nominal robot prediction $s_G^{\mathrm{nom}} = f_G(s_G,a;\xi)$ once.
		\STATE Cache attachment geometry, response context, and zero-wrench response into $C(x)$.
		\STATE Define dimensionless reaction map $\phi(x,w)=S_W^{-1}\Phi(x,S_W w)$ from the cached context.
		\STATE Set $w_0=0$ and evaluate $b=\phi(x,0)$ and $J=D_w\phi(x,0)$ via automatic differentiation.
		\STATE Solve $(I-J)w_1=b$ in~(25) via a dense $6\times 6$ linear solve.
		\STATE Reevaluate $\hat{s}_G'=G(x,S_W w_1)$ and $(\hat{s}_P',W_{\mathrm{check}})=f_P(s_P,\mathcal{E}(s_G,\hat{s}_G'),\kappa)$ from the same step-start input $x$.
		\STATE Compute dimensionless diagnostics $r_{\mathrm{lin}}$, $r_{\mathrm{nl}}$, and $r_T$ via~(27).
		\RETURN Synchronized next states $(\hat{s}_G',\hat{s}_P')$, wrench $S_W w_1$, and diagnostics.
	\end{algorithmic}
\end{algorithm}

\section{Efficient Gradient Recomputation}\label{sec:recompute}
\subsection{Full Gradient Formulation}
Assuming the models are locally differentiable and $A_{\mathrm{lin}}$ is invertible, exact differentiation of the linearized coupling step must account for the input dependence of both $b(x)$ and $A_{\mathrm{lin}}(x)$.
Applying total differentiation to $A_{\mathrm{lin}}(x)w_1(x) = b(x)$ in \eqref{eq:s2-scaled} gives $(dA_{\mathrm{lin}})w_1 + A_{\mathrm{lin}}\,dw_1 = db$. 
Substituting $dA_{\mathrm{lin}} = -dJ$ yields
\begin{equation}
	A_{\mathrm{lin}}\,dw_1 = db + (dJ)w_1.
	\label{eq:full-differential}
\end{equation}
Here, $db$ reflects the direct sensitivity of the unloaded reaction, whereas $(dJ)w_1$ captures how the local coupling Jacobian varies with the inputs. 
Retaining $(dJ)w_1$ is necessary for the exact first-order gradient of the solver, which introduces mixed second derivatives $D_x J = D_x D_w \phi$ of the local interaction map.

For a scalar loss and incoming wrench cotangent $\bar w=\partial L/\partial w_1$, the linear-solve pullback can be written as
\begin{equation}
	A_{\mathrm{lin}}^\top\lambda=\bar w,\qquad
	\bar b=\lambda,\qquad \bar J=\lambda w_1^\top.\label{eq:solve-adjoint}
\end{equation}
Indeed, $dL=\lambda^\top db+\lambda^\top(dJ)w_1$. 
The synchronized state evaluation also has direct input dependence. 
If $y=E(x,w_1(x))$ collects those outputs, then
\begin{equation}
	D_xy=\partial_xE+\partial_wE\,D_xw_1.\label{eq:outer-chain}
\end{equation}
Losses depending on returned Jacobians or diagnostics introduce their corresponding direct output paths as well. 

Note that \eqref{eq:full-differential} differs from standard implicit differentiation of a converged fixed point $w^*(x) = \phi(x, w^*(x))$, which satisfies $[I - D_w\phi(x, w^*)]D_x w^* = \partial_x\phi(x, w^*)$ when $I - D_w\phi(x, w^*)$ is invertible. 
﻿

\subsection{Recompute-Based Backpropagation}
Retaining the full higher-order derivative graph of the local coupling solve during the forward pass incurs substantial runtime and memory overhead.  
To decouple forward execution from differentiation, an on-demand gradient recomputation scheme is adopted.  
During the forward pass, the outer computation graph evaluates the nominal robot model $f_G$ once and assembles a wrench-invariant intermediate cache $C(x)$ comprising the step-start inputs, the nominal prediction $s_G^{\mathrm{nom}}$, the attachment-frame kinematics, and the zero-wrench response context.  
A custom automatic-differentiation operator saves $C(x)$ and executes the linearized coupling solve and synchronized update with gradient recording disabled. 
During backpropagation, the operator treats the active entries of $C(x)$ as local leaf variables and reconstructs the differentiable local graph through the interaction Jacobian $J$, the linear solve \eqref{eq:s2-scaled}, and the synchronized outputs \eqref{eq:synchronous}.  
For each cached entry $C_i$ and incoming output cotangent $\bar y_o$, the local replay computes the vector--Jacobian product 
\begin{equation} 
	\bar C_i = \sum_o (D_{C_i} y_o)^\top \bar y_o, 
	\label{eq:cache-vjp} 
\end{equation} 
which is returned to the outer graph to accumulate the total input gradient via the chain rule: 
\begin{equation} 
	\bar x = \sum_i (D_x C_i)^\top \bar C_i. 
	\label{eq:cache-chain} 
\end{equation} 
Because $s_G^{\mathrm{nom}}$ remains connected to the outer graph while the local replay operates solely on $C(x)$, full input sensitivities through $f_G$ are preserved without reevaluating the nominal robot model during the backward pass. 
﻿ 
This local replay explicitly preserves the mixed derivatives required for the $(dJ)w_1$ term in \eqref{eq:full-differential} and caches the reconstructed graph to support repeated first-order vector--Jacobian products from the same forward pass.  
Algorithm~\ref{alg:backward} summarizes the complete forward coupling procedure.

\begin{algorithm}[t]
	\caption{On-Demand Gradient-Recomputation Pullback}
	\label{alg:backward}
	\begin{algorithmic}[1]
		\REQUIRE Saved dynamic cache $C(x)$ and incoming output cotangents $\bar{y}$
		\STATE Identify cache entries in $C(x)$ requiring input gradients.
		\IF{no active cache entries exist}
		\RETURN Null gradients for all inputs.
		\ENDIF
		\IF{no local replay graph is cached}
		\STATE Create detached local leaves $V_i$ from $C_i$, enabling gradients on active entries.
		\STATE Reconstruct the cached coupling context using $V$ and frozen local models.
		\STATE Rerun Algorithm~\ref{alg:forward} from Step~3 without reevaluating $f_G$, retaining the graph through $J$, the linear solve, and all outputs.
		\STATE Store local leaves and reconstructed outputs as the replay graph.
		\ENDIF
		\STATE Select output--cotangent pairs with active derivative paths.
		\STATE Compute vector--Jacobian products $\bar{C}_i$ with respect to active $V_i$ via~(31) while retaining the replay graph.
		\RETURN Cache cotangents $\bar{C}_i$ to the outer graph to accumulate $\bar{x}$ via~(32).
	\end{algorithmic}
\end{algorithm}

In terms of complexity, the dense linear solve \eqref{eq:s2-scaled} scales as $O(d_W^3)$ with $d_W = 6$ regardless of the robot state dimension, while the dominant cost is constructing $J = D_w\phi(x,0)$ via six reverse- or forward-mode automatic-differentiation passes through the local coupling block.
Recomputation avoids retaining this higher-order graph during forward rollouts while keeping the backward replay confined to the compact local port.

\section{Experimental Results}\label{sec:experiments}

\subsection{Experimental Design}
The proposed compositional framework is evaluated in MuJoCo~\cite{mujoco} on a 29-actuated-joint Unitree G1 with a floating base, using a 20~ms control interval (four 5~ms simulation microsteps) and a 32-step (0.64~s) rollout horizon. 
﻿ 
\textbf{Platform and Payloads:} With the nominal G1 predictor and torso response kept frozen, three single-port payloads are swapped at the six-dimensional wrench interface (Table~\ref{tab:entities}).  
Both yokes mount on the torso shoulder site, and their endpoint kinematics and reaction wrenches are transported to the reference port via \eqref{eq:wrench-transport}, with site offsets detailed in Appendix~\ref{app:entities}.
Regardless of internal articulation, all three compositions resolve the same $6\times 6$ coupling system.

\begin{table}[t]
	\caption{Entities connected to the same frozen robot response}
	\label{tab:entities}\centering\footnotesize\setlength{\tabcolsep}{4pt}
	\begin{tabular}{lcll}\toprule
		Attachment & DoF & Payload dynamics & Torso site\\\midrule
		Rigid eccentric yoke & 0 & Rigid-body prior & Shoulder\\
		Inverted pendulum & 1 & Prior + residual & Top\\
		Swinging yoke & 2 & Two-branch prior + residual & Shoulder\\
		\bottomrule\end{tabular}
\end{table}

\textbf{Evaluation Protocols:} For the inverted pendulum, 24 native episodes are evaluated per stiffness regime across three LAFAN1 reference motions~\cite{lafan}, covering both an in-distribution stiffness ratio ($k_\theta/(mgl)=1.5$, within the 1.1--2 training range) and an out-of-distribution ratio ($3.0$).  
Two evaluation modes are considered: \emph{action replay} and \emph{Actor imagination}.  
For the yokes, eight registered phases of a walking clip are evaluated under recorded native-Actor action replay, covering balanced, front-, and rear-loaded rigid yokes (2 and 3~kg) as well as balanced and front-loaded swinging yokes (2~kg). 

\textbf{Baselines:} The proposed linearized implicit coupling (\emph{Linearized}) is compared against six baselines where matching outputs apply. 
\emph{Frozen G1} ignores the payload, while \emph{One-way} drives the payload with nominal G1 motion without reaction feedback (sharing the same robot state as \emph{Frozen G1}). 
\emph{Explicit} performs one unsynchronized feedback exchange, and \emph{Relaxed} runs four under-relaxed fixed-point updates ($\beta=0.35$) with synchronized state reevaluation. 
\emph{Joint} is a separately trained end-to-end pendulum model. 
Finally, \emph{OracleW} serves as a privileged reference supplying recorded native wrenches to the robot response model.

\subsection{Compositional Prediction Across Payloads}
\begin{figure*}[t] 
	\centering\includegraphics[width=0.85\textwidth]{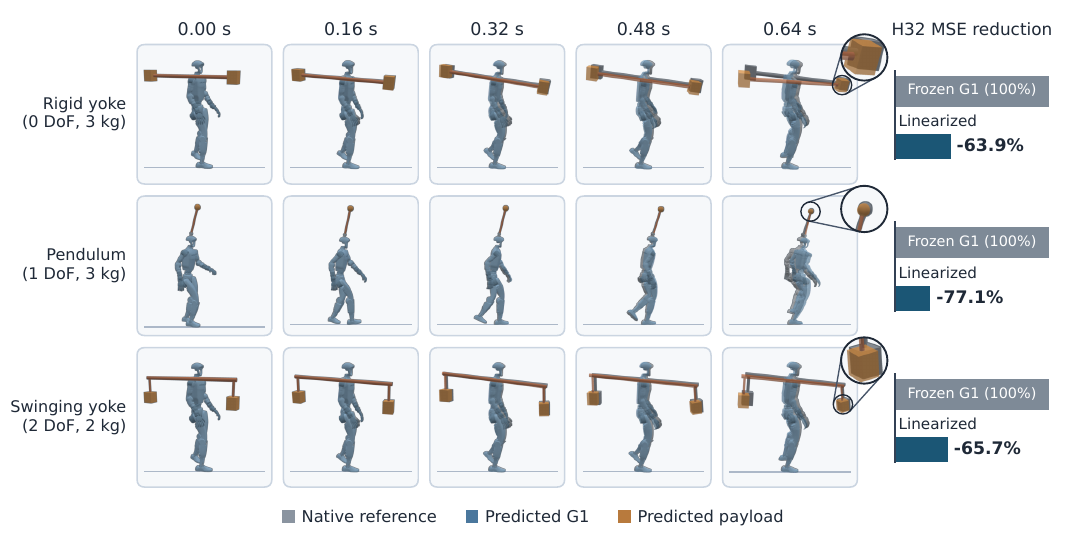} 
	\caption{Zero-shot compositional rollouts across three payload topologies using the same robot model and torso response.  
		Each column compares the \emph{Linearized} prediction (blue G1, amber payload) against the native MuJoCo reference (gray outline) at matching timestamps, rendered from a fixed world camera per row framed solely on native geometry.  
		The two yokes show registered front-loaded phase-1 windows under recorded actions, while the pendulum shows out/replay episode~7.  
		The 3~kg rigid yoke has no internal articulation, whereas the two hanging masses of the 2~kg swinging yoke rotate independently about their shared base.} 
	\label{fig:film-payloads} 
\end{figure*}

Reusing the same frozen robot model and torso response across all three attachments yields consistent zero-shot accuracy gains in H32 whole-body prediction (Table~\ref{tab:crosspayload}). 
Relative to \emph{Frozen G1}, \emph{Linearized} reduces the aggregate normalized endpoint MSE by 77.1\% on the out-of-distribution pendulum and by 75.4\%, 63.9\%, and 65.7\% across the 2~kg rigid, 3~kg rigid, and 2~kg swinging yokes, respectively, with every paired 95\% confidence interval strictly negative and improvements observed in every evaluable yoke phase. 
Bidirectional feedback simultaneously benefits the attached payload, reducing mean absolute fore and aft hinge errors on the swinging yoke from 0.245 and 0.392~rad under \emph{One-way} driving to 0.105 and 0.100~rad (more than halving both errors). 
As illustrated in Figure~\ref{fig:film-payloads}, the composed predictions closely track both whole-body posture and payload articulation against the native reference across all three topologies without joint retraining. 
The remaining error appears primarily in unaligned world-frame root translation ($\Delta p$ of 4.67--9.61~cm over 0.64~s), reflecting accumulated root-velocity bias ($\Delta v$) during open-loop rollout despite substantial improvements across the 58 joint-space and attitude coordinates in \eqref{eq:state-error}.

\begin{table*}[t]
	\caption{H32 endpoint prediction with frozen robot weights. 
		Differences denote \emph{Linearized} minus \emph{Frozen G1}, with brackets showing paired 95\% bootstrap intervals. 
		Root columns report changes in world-frame error, where positive values indicate higher error.}
	\label{tab:crosspayload}\centering\footnotesize\setlength{\tabcolsep}{3.5pt}
	\begin{tabular}{lrrrrrl}\toprule
		Payload / cohort & Frozen G1 & Linearized & MSE difference [95\%] & $\Delta p$ (cm) & $\Delta v$ (m/s) & Used / planned\\\midrule
		Pendulum, out / replay & 3.401 & 0.780 & $-2.621$ [$-4.475,-1.229$] & $+4.67$ & $+0.006$ & 24/24 episodes\\\midrule
		Rigid yoke, 2 kg & 1.444 & 0.355 & $-1.089$ [$-1.467,-0.836$] & $+5.95$ & $+0.158$ & 7/8 phases\\
		Rigid yoke, 3 kg & 2.611 & 0.943 & $-1.668$ [$-2.538,-0.999$] & $+9.61$ & $+0.184$ & 7/8 phases\\
		Swinging yoke, 2 kg & 1.294 & 0.444 & $-0.851$ [$-1.013,-0.694$] & $+6.73$ & $+0.246$ & 6/8 phases\\\bottomrule
	\end{tabular}
\end{table*}

For Table~\ref{tab:crosspayload}, pendulum MSEs are averaged over the 24 episodes (with physical root errors computed as endpoint RMSEs), and paired 95\% confidence intervals are obtained via 4\,000 episode-bootstrap resamples. 
For the yokes, the primary smooth evaluation set retains windows with complete native H32 references and without extraneous payload contacts or joint-limit activations.  
Yoke metrics and endpoint root norms are averaged hierarchically with equal weighting across complete window triplets, configurations, and phases, with paired intervals estimated via 10\,000 phase-block bootstrap resamples. 
﻿ 

\begin{figure*}[t]
	\centering\includegraphics[width=0.85\textwidth]{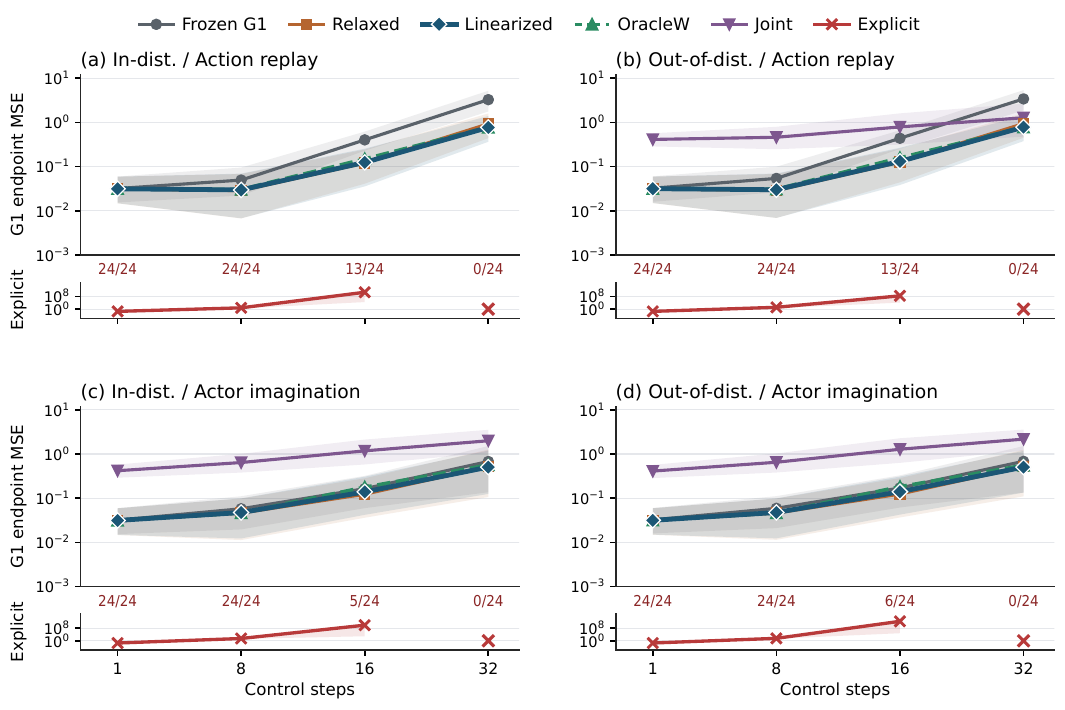}
	\caption{Pendulum G1 endpoint MSE across the four evaluated horizons. 
		Rows correspond to action replay and Actor imagination, and columns correspond to in-distribution and out-of-distribution stiffness regimes. 
		Shaded bands denote 95\% episode-bootstrap intervals, and \emph{Frozen G1} shares identical robot trajectories with \emph{One-way}. 
		For \emph{Explicit}, curves reflect finite predictions only, with surviving episode counts shown above each horizon and an isolated cross at step 32 denoting complete divergence.}
	\label{fig:horizons}
\end{figure*}

On the out-of-distribution action-replay pendulum cohort, \emph{Linearized} achieves an H32 G1 MSE of 0.780, outperforming both \emph{Relaxed} (0.933) and the jointly trained \emph{Joint} baseline (1.276) while closely matching the privileged \emph{OracleW} reference (0.780). 
Consistent with Table~\ref{tab:crosspayload}, its world-frame root position RMSE is 0.157~m compared to 0.111~m for \emph{Frozen G1}. 
Across all four pendulum regimes (Fig.~\ref{fig:horizons} and Appendix~\ref{app:diagnostics}), \emph{Linearized} delivers consistent gains over \emph{Frozen G1} under action replay, whereas the paired 95\% intervals span zero under Actor imagination where closed-loop policy feedback introduces additional trajectory variance.

In terms of interaction wrench accuracy on the out-of-distribution action-replay cohort, the 22 episodes without payload--ground contact yield a vertical force RMSE of 3.764~N across episode means. 
By contrast, 13 impact steps from a single contacting episode incur a pooled RMSE of 378.10~N and account for 98.37\% of the cohort squared vertical-force error (Appendix~\ref{app:diagnostics}), marking the operating boundary of the contact-free payload prior.  
﻿ 
Overall, these results confirm that a single frozen robot model and torso response generalize zero-shot across 0-, 1-, and 2-DoF payloads, reducing aggregate whole-body error by 64\%--77\% under action replay while matching privileged wrench feedback on the pendulum and preserving accurate force prediction in contact-free regimes. 
Residual discrepancies concentrate primarily in open-loop root translation drift and unmodeled external impacts.

\subsection{Effect of Within-Step Coupling}
Against four relaxed updates the clearest gain from one linearized solve occurred on the 3-kg rigid yoke: G1 MSE fell by 1.363 on average, with improvements in all seven paired phases, as shown in Table~\ref{tab:solver}.  
At 2~kg both yokes gave small differences with intervals spanning zero.  
Out/replay payload-angle RMSE was 0.0594~rad for the linearized solver versus 0.0547~rad for relaxed iteration. 

\begin{table}[t]
\centering\caption{Linearized minus relaxed H32 G1 MSE on the smooth yoke set. Last column counts strictly lower MSE.}\label{tab:solver}\footnotesize
\begin{tabular}{lrrr}\toprule
Layer & Difference & Paired 95\% interval & Improved\\\midrule
Rigid, 2 kg & $+0.015$ & [$-0.022,0.057$] & 2/7\\
Rigid, 3 kg & $-1.363$ & [$-1.841,-0.916$] & 7/7\\
Swinging, 2 kg & $+0.032$ & [$-0.024,0.077$] & 1/6\\\bottomrule
\end{tabular}
\end{table}

Local Jacobian analysis reveals the reason explicit coupling fails under bidirectional interaction.  
Across the 24 out-of-distribution pendulum initial states, the zero-wrench coupling Jacobian $D_w\varphi(x,0)$ exhibits a mean spectral radius of 3.53. 
Consequently, \emph{Explicit} diverges rapidly, retaining only 13/24 finite pendulum rollouts at H16 (conditional MSE $2.78\times10^8$) and 0/24 at H32. 
Across the 168 complete yoke windows, \emph{Explicit} reaches H32 on only a single rear-loaded 2~kg rigid case with an MSE of 2159.67. 
Even pairing a single explicit exchange with synchronized reevaluation leaves a mean initial relative nonlinear residual of 2.64 on the out-of-distribution pendulum cohort, confirming that output synchronization alone cannot stabilize non-contractive feedback.

Implicit coupling across the six-dimensional port restores numerical stability across all evaluated cohorts.  
Starting from zero wrench, \emph{Relaxed} applies four damped updates ($\beta=0.35$), whereas \emph{Linearized} solves \eqref{eq:s2-scaled} once and synchronously updates both entities via \eqref{eq:synchronous}.  
Over the full out-of-distribution action-replay pendulum rollouts, this single-step linearization reduces the mean relative fixed-point residual by more than an order of magnitude relative to \emph{Relaxed} (from 0.319 to 0.030). 
\begin{figure*}[t]
	\centering\includegraphics[width=0.85\textwidth]{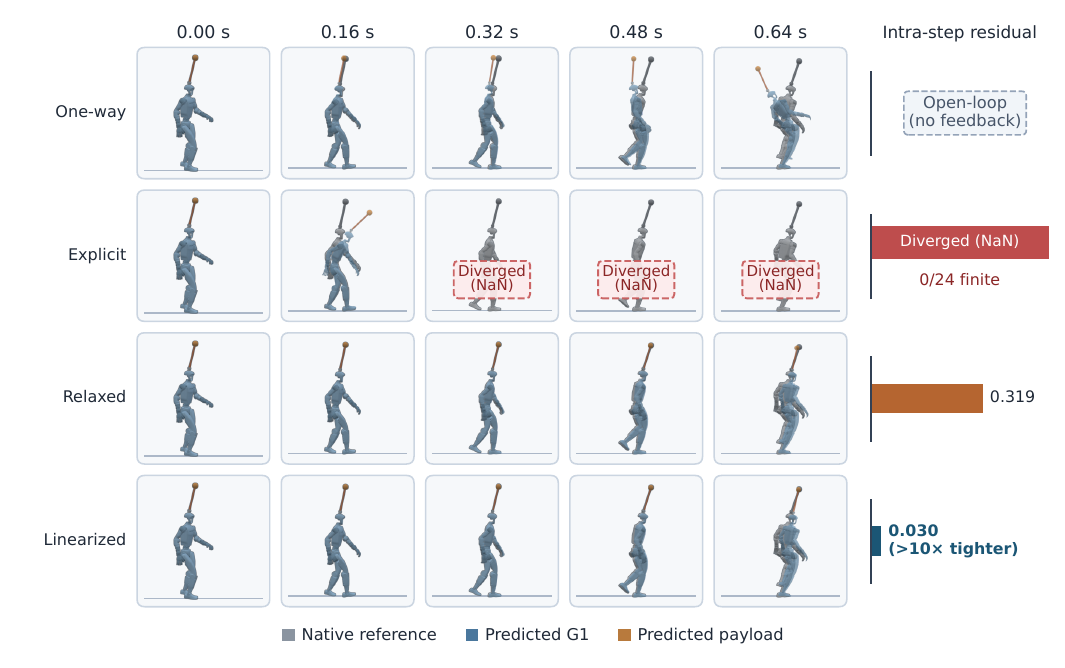}
	\caption{Visual comparison of four feedback rules on the same out-of-distribution
		action-replay pendulum episode under identical recorded actions and camera
		framing. The native MuJoCo reference (gray outline) and colored predictions are
		rendered at their actual world positions. \emph{Explicit} becomes nonfinite
		before H16, whereas both \emph{Relaxed} and \emph{Linearized} remain finite
		and aligned through H32.}
	\label{fig:film-methods}
\end{figure*} 
Figure~\ref{fig:film-methods} contrasts these coupling mechanisms visually on a representative pendulum rollout, showing that \emph{One-way} accumulates pronounced drift in both robot posture and pendulum angle, \emph{Explicit} becomes nonfinite prior to H16, and both implicit schemes maintain stable, closely aligned trajectories through H32.

A factorial ablation on the swinging yoke further demonstrates that within-step coupling fidelity outweighs standalone payload refinement in whole-body prediction.  
Although adding the learned residual reduces independent moving-base angle RMSE across eight test episodes from 0.797/0.982 to 0.225/0.212~mrad, the resulting hybrid-minus-prior shifts in coupled H32 G1 MSE are negligible.  
Taken together, these findings confirm that accurate within-step coupling governs compositional stability and whole-body accuracy, with single-step linearization delivering tighter port consistency than relaxation and decisive gains under heavier inertial coupling.

\subsection{Gradient Fidelity and Runtime}
Differentiability is evaluated in two aspects of the out-of-distribution pendulum: algorithmic exactness of the recomputed automatic differentiation (AD) and physical fidelity against native MuJoCo sensitivities.  
To verify that on-demand recomputation preserves the exact first-order derivative of the linearized solver, including the $(dJ)w_1$ term in \eqref{eq:full-differential}, AD gradients are compared against float64 central finite differences ($\epsilon=10^{-4}$) of the same one-step map across 12 out-of-distribution states.  
The maximum relative block errors remain below $2.2\times10^{-9}$ for robot actions, $7.4\times10^{-9}$ for payload states, and $4.8\times10^{-7}$ for physical parameters, confirming exact differentiation of the implemented solver. 
﻿ 
Physical gradient alignment is then evaluated against one-step MuJoCo central finite differences ($\epsilon=10^{-3}$) at step~16 of the 24 out-of-distribution episodes (Fig.~\ref{fig:gradients}, with metric definitions and active-set handling detailed in Appendix~\ref{app:diagnostics}).  
For state and action couplings, \emph{Linearized} achieves strong directional alignment, reaching mean cosines of 0.962 for action-to-payload and 0.913 for payload-state-to-G1 sensitivities alongside moderate magnitude overestimation (norm ratios of 1.523 and 1.313). More critically, parameter sensitivities expose a decisive separation between implicit solvers along three mass perturbation paths defined in Appendix~\ref{app:entities}: varying mass alone (\emph{coordinate}), updating hinge inertia consistently at fixed spring stiffness (\emph{fixed-spring}), and scaling stiffness to preserve $k_\theta/(mgl)$ (\emph{fixed-ratio}).  
Across these three paths, \emph{Linearized} maintains positive directional alignment (cosines of 0.526, 0.654, and 0.777) and well-calibrated magnitudes (norm ratios of 0.962, 0.674, and 0.953).  
By contrast, \emph{Relaxed} degrades severely on parameter gradients, dropping to mean cosines of $-0.058$, $-0.104$, and 0.252 with inflated norm ratios near 2.0.  
Overall, these results confirm that exact differentiation through the single-step linear solve preserves both cross-entity and physically consistent parameter sensitivities, whereas truncated fixed-point iteration loses directional reliability.

\begin{figure*}[t]
	\centering
	\subfloat[Directional alignment]{
		\includegraphics[height=2.45in]{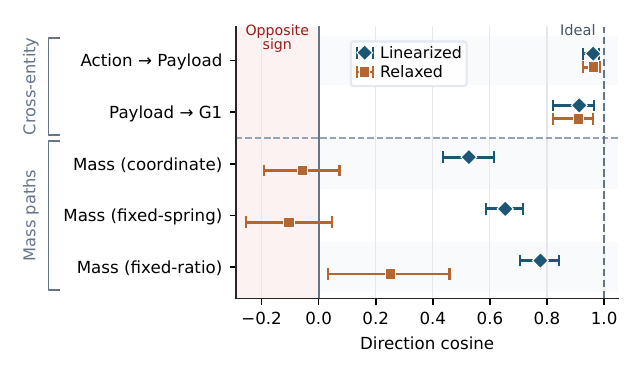}
		\label{fig:gradients_cos}%
	}\hfill
	\subfloat[Magnitude calibration]{
		\includegraphics[height=2.45in]{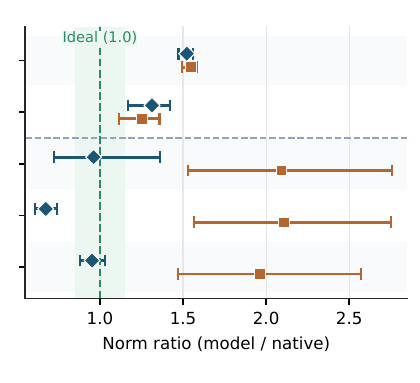}
		\label{fig:gradients_norm}%
	}
	\caption{One-step physical gradient alignment against native MuJoCo central finite differences ($\epsilon=10^{-3}$) across 24 out-of-distribution pendulum states, grouped into cross-entity couplings and the three mass perturbation paths in Appendix~A. 
		(a)~Direction cosine measures directional agreement over flattened scaled Jacobian blocks, where $1.0$ denotes exact alignment and negative values indicate sign reversal. 
		(b)~Norm ratio divides the predicted block L2 norm by the native reference norm, where $1.0$ denotes matched sensitivity magnitude. Markers and whiskers report means and 95\% episode-bootstrap intervals.}
	\label{fig:gradients}
\end{figure*}
\begin{figure}[t]
	\centering\includegraphics[width=.94\columnwidth]{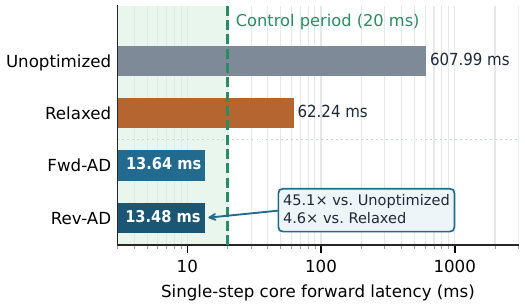}
	\caption{Median core-model H1 forward latency on an RTX~5090 (FP32, batch size~1, five timed repeats). 
		The dashed line marks the 20~ms control period. 
		Timings include the nominal G1 model and exclude the Actor, host transfers, cold compilation, and backward differentiation. 
		Cumulative H32 latencies and peak allocated memory are reported in Appendix~\ref{app:diagnostics}.}
	\label{fig:runtime}
\end{figure}

In terms of computational efficiency, on-demand recomputation substantially reduces single-step core forward latency on the pendulum benchmark
(Fig.~\ref{fig:runtime}). 
On an RTX~5090, the recomputed reverse-mode (\emph{Rev-AD}) and forward-mode (\emph{Fwd-AD}) implementations require median times of 13.48 and 13.64~ms per control step, respectively, fitting within the 20~ms control period. 
Relative to the unoptimized linearized implementation (607.99~ms) and \emph{Relaxed} (62.24~ms), \emph{Rev-AD} achieves $45.1\times$ and $4.6\times$ speedups, respectively, while also reducing peak allocated GPU memory (Appendix~\ref{app:diagnostics}). 
Thus, on-demand recomputation makes linearized implicit coupling faster than multi-step relaxation without sacrificing first-order gradient fidelity.

\section{Conclusion}\label{sec:conclusion}
This paper presented a compositional embodied world modeling framework that couples independently modeled dynamical entities across a shared six-dimensional spatial wrench interface without joint retraining.  
By combining a nominal robot predictor and a zero-wrench-preserving torso admittance with analytical or learned payload dynamics, the framework resolves non-contractive bidirectional interaction through a single-step linearized implicit solve and synchronized state updates.  
To enable efficient differentiation, an on-demand gradient-recomputation scheme preserves the exact first-order derivative of the finite solver, including the input sensitivity of the local coupling Jacobian, without retaining the higher-order derivative graph during forward rollouts. 

Evaluations on a 29-DoF Unitree G1 in MuJoCo demonstrated zero-shot generalization of the same frozen robot base and torso response across 0-, 1-, and 2-DoF payloads.  
Relative to explicit coupling and multi-step relaxation, single-step linearized implicit coupling eliminated numerical divergence, tightened intra-step consistency, and preserved physically meaningful cross-entity and parameter sensitivities while bringing single-step core latency within the control period through on-demand recomputation.  
Building on these fast differentiable predictions, future work will integrate the composed world model directly into downstream policy optimization and model-based control.  
Extending the formulation to contact-aware payload priors, multi-port interaction topologies, and end-to-end closed-loop validation on physical humanoid hardware constitutes the remaining primary steps.

\appendices
\section{Entity and Port Specifications}\label{app:entities}
The nominal state transition uses a $133$--$2048$--$2048$--$2048$--$70$ network and a separate termination head with $8\,815\,111$ frozen parameters in total. 
The anchored response uses the same $121$--$128$--$128$--$70$ map twice in \eqref{eq:admittance} with 41\, 158 weights shared.  
For the top-mounted pendulum, the 22-input residual uses two 128-wide hidden layers and two heads of sizes 2 and 6 (20\,488 weights). The hinge dynamics are supplied by the physical prior.  
Component training used independent moving-base payload episodes, divided into 140/28/28 as training/validation/test sets, respectively. And robot external-wrench episodes into 72/18/18.  
The 28-input feature comparison reuses the same payload data.  
The intervals in Section~\ref{sec:experiments} describe variation across held-out episodes or phases, conditional on the selected weights. 
﻿ 
The pendulum pivots around local $+y$ at torso coordinates $(0,0,0.520)$~m.  
Its test mass was 3~kg, center-of-mass distance $l=0.35$~m and damping $6~\mathrm{N\,m\,s/rad}$.  
The generator places 10\% of the mass in a rod of radius 0.012~m and length $l/0.95$, and 90\% in a sphere of radius 0.04~m.  
Its hinge moment is 
\begin{equation} 
	\begin{aligned}I_h&=m(a_I l^2+c_I),\qquad a_I=1.03416436,\\ 
		c_I&=0.0005796~\mathrm{m}^2.\end{aligned} 
	\label{eq:actual-inertia} 
\end{equation} 
For $\kappa=(m,l,I_h,k_\theta,b_\theta)$ the coordinate mass tangent is $(1,0,0,0,0)^\top$.  
A fixed-spring tangent sets its inertia component to $a_I l^2+c_I$; a fixed-ratio tangent additionally sets its stiffness component to $k_\theta/m$.  
Both preserve geometry and damping.  
The coordinate partial probes the input parameterization; the latter two probe specified changes in the physical assembly. 
﻿ 
The yoke mount $N$ has torso coordinates $x=0$, $y=-0.088$~m and $z=0.305$~m.  
Its axes coincide with those of the original port $O$ on the same body, with $r_{ON}=(0,-0.088,-0.215)$~m.  
Thus $v_N=v_O+\omega\times r_{ON}$ with vectors in a common frame; the moment about $O$ adds $r_{ON}\times F$ to the moment about $N$ [\eqref{eq:wrench-transport}].  
Four native force/torque samples are expressed about the fixed step-start site and axes before averaging as in \eqref{eq:mean-wrench}.  
Forces are in N, moments in N\,m.  
The rigid model transports the inertial and gravity wrench of the mounted mass distribution.  
The swinging prior treats the two suspended branches as hinges about local $+y$ with zero angles hanging down.  
The hybrid adds a residual to this prior.  
Both branches receive the same base motion and return one combined wrench to the robot.

\section{Additional Comparisons and Diagnostics}\label{app:diagnostics}

\begin{table}[t]
	\centering
	\caption{Paired H32 pendulum MSE differences (Linearized minus baseline, 95\% intervals, 24 episodes).}
	\label{tab:pendpairs}\footnotesize\setlength{\tabcolsep}{4pt}
	\begin{tabular}{@{}lrr@{}}\toprule
		Stiffness & vs. Frozen G1 & vs. Relaxed\\\midrule
		\multicolumn{3}{@{}l}{\emph{Action replay}}\\
		\enspace In ($1.5$) & $-2.50$ [$-4.34,-1.15$] & $-0.154$ [$-0.474,0.039$]\\
		\enspace Out ($3.0$) & $-2.62$ [$-4.48,-1.23$] & $-0.153$ [$-0.469,0.039$]\\
		\midrule
		\multicolumn{3}{@{}l}{\emph{Actor imagination}}\\
		\enspace In ($1.5$) & $-0.172$ [$-0.599,0.085$] & $-0.018$ [$-0.117,0.048$]\\
		\enspace Out ($3.0$) & $-0.178$ [$-0.649,0.099$] & $-0.015$ [$-0.112,0.050$]\\\bottomrule
	\end{tabular}
\end{table}

Table~\ref{tab:pendpairs} reports the paired H32 pendulum MSE differences across all four evaluation regimes in Fig.~\ref{fig:horizons} (24 matched episodes per regime, with 95\% episode-bootstrap intervals), confirming consistent gains over \emph{Frozen G1} under action replay while capturing policy-induced variance under Actor imagination.

On the independent robot response network, anchored training reduces H1 wrench-effect MSE from 0.02683 to 0.01811 across 287 test windows and raises the mean local wrench-Jacobian cosine from 0.632 to 0.911 on a 12-state native probe, providing the local sensitivity fidelity required for single-step linearized coupling.

For the native gradient evaluation in Fig.~\ref{fig:gradients}, the action-to-payload and payload-state-to-robot Jacobians have dimensions $2\times 29$ and $70\times 2$, respectively. 
Directional cosines are evaluated over flattened scaled blocks, and norm ratios divide the model norm by the native norm, omitting pairs whose relevant norm does not exceed $10^{-12}$. 
All five reported blocks and mass paths yielded 24 defined pairs at $\epsilon=10^{-3}$, including one payload-state pair containing a native contact active-set switch. 
On the same 24 states, \emph{Relaxed} yielded mean mass-gradient cosines of $-0.058$ (\emph{coordinate}) and $-0.104$ (\emph{fixed-spring}) with both 95\% intervals spanning zero, and 0.252 [0.032, 0.459] along the \emph{fixed-ratio} path. 
Detaching explicit physical parameters inside the learned payload residual while keeping differentiation through the analytical prior leaves forward predictions unchanged and produces a nearly identical \emph{fixed-spring} cosine (0.652 versus 0.654 under full AD).

\begin{table}[t] 
	\centering 
	\caption{Pendulum vertical force RMSE over H1--32 (out/replay).} 
	\label{tab:contact}\footnotesize 
	\begin{tabular}{lrrr}\toprule 
		Subset & Episodes & Steps & Pooled RMSE (N)\\\midrule 
		All episodes & 24 & 768 & 49.60\\ 
		Contact-free (full record) & 22 & 704 & 4.27\\ 
		Contact-free (within H32) & 23 & 736 & 4.29\\ 
		Pre-impact steps & 2 & 42 & 9.96\\ 
		Impact steps & 1 & 13 & 378.10\\\bottomrule 
	\end{tabular} 
\end{table} 
﻿ 
Table~\ref{tab:contact} breaks down the pooled H1--32 vertical force RMSE on the out-of-distribution action-replay pendulum cohort, where the mean per-episode RMSE across all 24 episodes is 13.74~N.  
Among the two episodes that touch the ground, only one contacts within the 0.64~s H32 horizon (at 0.205~s, whereas the other touches down at 2.000~s).  
Across all contact-free trajectories inside H32, the predicted vertical interaction force remains tightly calibrated at 4.29~N pooled RMSE, confirming that large force errors are confined strictly to unmodeled impact events. 
﻿ 
\begin{table}[t] 
	\centering 
	\caption{Pendulum core forward latency and peak H1 GPU memory (out/replay, 
		median of five runs).} 
	\label{tab:runtime}\footnotesize 
	\begin{tabular}{lrrr}\toprule 
		Implementation & H1 (ms) & H32 (ms) & H1 peak (MiB)\\\midrule 
		Relaxed & 62.24 & 2\,070.64 & 171.66\\ 
		Unoptimized linearized & 607.99 & 19\,246.44 & 173.05\\ 
		Recomputed Rev-AD & 13.48 & 432.77 & 139.75\\ 
		Recomputed Fwd-AD & 13.64 & 442.56 & 139.73\\\bottomrule 
	\end{tabular} 
\end{table} 
﻿ 
Table~\ref{tab:runtime} complements Fig.~\ref{fig:runtime} with cumulative H32 core forward latencies and peak H1 allocated GPU memory.  
On-demand recomputation preserves the roughly $45\times$ speedup over the unoptimized linearized implementation across the full 32-step rollout while reducing peak H1 GPU memory by about 19\% (from 173.05 to 139.75~MiB).



\begin{thebibliography}{10}
\providecommand{\url}[1]{#1}
\csname url@samestyle\endcsname
\providecommand{\newblock}{\relax}
\providecommand{\bibinfo}[2]{#2}
\providecommand{\BIBentrySTDinterwordspacing}{\spaceskip=0pt\relax}
\providecommand{\BIBentryALTinterwordstretchfactor}{4}
\providecommand{\BIBentryALTinterwordspacing}{\spaceskip=\fontdimen2\font plus
\BIBentryALTinterwordstretchfactor\fontdimen3\font minus
  \fontdimen4\font\relax}
\providecommand{\BIBforeignlanguage}[2]{{%
\expandafter\ifx\csname l@#1\endcsname\relax
\typeout{** WARNING: IEEEtran.bst: No hyphenation pattern has been}%
\typeout{** loaded for the language `#1'. Using the pattern for}%
\typeout{** the default language instead.}%
\else
\language=\csname l@#1\endcsname
\fi
#2}}
\providecommand{\BIBdecl}{\relax}
\BIBdecl

\bibitem{planet}
\BIBentryALTinterwordspacing
D.~Hafner, T.~Lillicrap, I.~Fischer, R.~Villegas, D.~Ha, H.~Lee, and
  J.~Davidson, ``{Learning Latent Dynamics for Planning from Pixels},'' in
  \emph{Proceedings of the 36th International Conference on Machine Learning},
  ser. Proceedings of Machine Learning Research, vol.~97, 2019, pp. 2555--2565.
  [Online]. Available: \url{https://proceedings.mlr.press/v97/hafner19a.html}
\BIBentrySTDinterwordspacing

\bibitem{dreamer}
\BIBentryALTinterwordspacing
D.~Hafner, T.~Lillicrap, J.~Ba, and M.~Norouzi, ``{Dream to Control: Learning
  Behaviors by Latent Imagination},'' in \emph{International Conference on
  Learning Representations}, 2020. [Online]. Available:
  \url{https://openreview.net/pdf?id=S1lOTC4tDS}
\BIBentrySTDinterwordspacing

\bibitem{dreamerv3}
\BIBentryALTinterwordspacing
D.~Hafner, J.~Pasukonis, J.~Ba, and T.~Lillicrap, ``{Mastering diverse control
  tasks through world models},'' \emph{Nature}, vol. 640, pp. 647--653, 2025.
  [Online]. Available: \url{https://www.nature.com/articles/s41586-025-08744-2}
\BIBentrySTDinterwordspacing

\bibitem{randomization}
\BIBentryALTinterwordspacing
J.~Tobin, R.~Fong, A.~Ray, J.~Schneider, W.~Zaremba, and P.~Abbeel, ``{Domain
  Randomization for Transferring Deep Neural Networks from Simulation to the
  Real World},'' arXiv:1703.06907, 2017. [Online]. Available:
  \url{https://arxiv.org/abs/1703.06907}
\BIBentrySTDinterwordspacing

\bibitem{supermimic}
\BIBentryALTinterwordspacing
Q.~Liao, Y.~Shao, J.~Long, K.~Zakka, R.~Horowitz, P.~Abbeel, and K.~Sreenath,
  ``{SuperMimic: Scaling Humanoid Whole-Body Control with One Differentiable
  World Model},'' arXiv:2610.28480, 2026. [Online]. Available:
  \url{https://arxiv.org/abs/2610.28480}
\BIBentrySTDinterwordspacing

\bibitem{interaction}
\BIBentryALTinterwordspacing
P.~Battaglia, R.~Pascanu, M.~Lai, D.~J. Rezende, and K.~Kavukcuoglu,
  ``{Interaction Networks for Learning about Objects, Relations and Physics},''
  in \emph{Advances in Neural Information Processing Systems}, vol.~29, 2016.
  [Online]. Available:
  \url{https://proceedings.neurips.cc/paper/2016/hash/3147da8ab4a0437c15ef51a5cc7f2dc4-Abstract.html}
\BIBentrySTDinterwordspacing

\bibitem{nri}
\BIBentryALTinterwordspacing
T.~Kipf, E.~Fetaya, K.-C. Wang, M.~Welling, and R.~Zemel, ``{Neural Relational
  Inference for Interacting Systems},'' in \emph{Proceedings of the 35th
  International Conference on Machine Learning}, ser. Proceedings of Machine
  Learning Research, vol.~80, 2018, pp. 2688--2697. [Online]. Available:
  \url{https://proceedings.mlr.press/v80/kipf18a.html}
\BIBentrySTDinterwordspacing

\bibitem{cswm}
\BIBentryALTinterwordspacing
T.~Kipf, E.~van~der Pol, and M.~Welling, ``{Contrastive Learning of Structured
  World Models},'' in \emph{International Conference on Learning
  Representations}, 2020. [Online]. Available:
  \url{https://openreview.net/pdf/9358897ed5bc9ee514546d3e76b158e0bdb4da56.pdf}
\BIBentrySTDinterwordspacing

\bibitem{gns}
\BIBentryALTinterwordspacing
A.~Sanchez-Gonzalez, J.~Godwin, T.~Pfaff, R.~Ying, J.~Leskovec, and
  P.~Battaglia, ``{Learning to Simulate Complex Physics with Graph Networks},''
  in \emph{Proceedings of the 37th International Conference on Machine
  Learning}, ser. Proceedings of Machine Learning Research, vol. 119, 2020, pp.
  8459--8468. [Online]. Available:
  \url{https://proceedings.mlr.press/v119/sanchez-gonzalez20a.html}
\BIBentrySTDinterwordspacing

\bibitem{delan}
\BIBentryALTinterwordspacing
M.~Lutter, C.~Ritter, and J.~Peters, ``{Deep Lagrangian Networks: Using Physics
  as Model Prior for Deep Learning},'' in \emph{International Conference on
  Learning Representations}, 2019. [Online]. Available:
  \url{https://openreview.net/pdf?id=BklHpjCqKm}
\BIBentrySTDinterwordspacing

\bibitem{constraintgn}
\BIBentryALTinterwordspacing
Y.~Rubanova, A.~Sanchez-Gonzalez, T.~Pfaff, and P.~Battaglia,
  ``{Constraint-based graph network simulator},'' in \emph{Proceedings of the
  39th International Conference on Machine Learning}, ser. Proceedings of
  Machine Learning Research, vol. 162, 2022, pp. 18\,844--18\,870. [Online].
  Available: \url{https://proceedings.mlr.press/v162/rubanova22a.html}
\BIBentrySTDinterwordspacing

\bibitem{difftaichi}
\BIBentryALTinterwordspacing
Y.~Hu, L.~Anderson, T.-M. Li, Q.~Sun, N.~Carr, J.~Ragan-Kelley, and F.~Durand,
  ``{DiffTaichi: Differentiable Programming for Physical Simulation},'' in
  \emph{International Conference on Learning Representations}, 2020. [Online].
  Available:
  \url{https://openreview.net/pdf/6d9976c7113eb4ad907e38be6d4797388ff35a3b.pdf}
\BIBentrySTDinterwordspacing

\bibitem{deq}
\BIBentryALTinterwordspacing
S.~Bai, J.~Z. Kolter, and V.~Koltun, ``{Deep Equilibrium Models},'' in
  \emph{Advances in Neural Information Processing Systems}, vol.~32, 2019.
  [Online]. Available:
  \url{https://proceedings.neurips.cc/paper/2019/hash/01386bd6d8e091c2ab4c7c7de644d37b-Abstract.html}
\BIBentrySTDinterwordspacing

\bibitem{cosimulation}
\BIBentryALTinterwordspacing
C.~Gomes, C.~Thule, D.~Broman, P.~G. Larsen, and H.~Vangheluwe,
  ``{Co-simulation: State of the art},'' arXiv:1702.00686, 2017. [Online].
  Available: \url{https://arxiv.org/abs/1702.00686}
\BIBentrySTDinterwordspacing

\bibitem{reproduction}
\BIBentryALTinterwordspacing
{CuboiLeo}, ``{SuperMimic-Reproduced},'' Software repository, 2026, archived
  implementation at commit ba6105349069bf040f1fdad60873d13138d505a2; accessed
  Nov. 17, 2026. [Online]. Available:
  \url{https://github.com/CuboiLeo/SuperMimic-Reproduced}
\BIBentrySTDinterwordspacing

\bibitem{lafan}
\BIBentryALTinterwordspacing
F.~G. Harvey, M.~Yurick, D.~Nowrouzezahrai, and C.~Pal, ``{Robust Motion
  In-betweening},'' arXiv:2102.04942, 2021. [Online]. Available:
  \url{https://arxiv.org/abs/2102.04942}
\BIBentrySTDinterwordspacing

\bibitem{mujoco}
\BIBentryALTinterwordspacing
E.~Todorov, T.~Erez, and Y.~Tassa, ``{MuJoCo: A physics engine for model-based
  control},'' in \emph{IEEE/RSJ International Conference on Intelligent Robots
  and Systems}, 2012. [Online]. Available:
  \url{https://roboti.us/lab/papers/TodorovIROS12.pdf}
\BIBentrySTDinterwordspacing

\bibitem{featherstone}
\BIBentryALTinterwordspacing
R.~Featherstone, \emph{{Rigid Body Dynamics Algorithms}}.\hskip 1em plus 0.5em
  minus 0.4em\relax Springer, 2008. [Online]. Available:
  \url{https://link.springer.com/book/10.1007/978-1-4899-7560-7}
\BIBentrySTDinterwordspacing

\bibitem{implicitdiff}
\BIBentryALTinterwordspacing
M.~Blondel, Q.~Berthet, M.~Cuturi, R.~Frostig, S.~Hoyer, F.~Llinares-L{\'o}pez,
  F.~Pedregosa, and J.-P. Vert, ``{Efficient and Modular Implicit
  Differentiation},'' in \emph{Advances in Neural Information Processing
  Systems}, vol.~35, 2022. [Online]. Available:
  \url{https://proceedings.neurips.cc/paper_files/paper/2022/hash/228b9279ecf9bbafe582406850c57115-Abstract.html}
\BIBentrySTDinterwordspacing

\bibitem{checkpointing}
\BIBentryALTinterwordspacing
T.~Chen, B.~Xu, C.~Zhang, and C.~Guestrin, ``{Training Deep Nets with Sublinear
  Memory Cost},'' arXiv:1604.06174, 2016. [Online]. Available:
  \url{https://arxiv.org/abs/1604.06174}
\BIBentrySTDinterwordspacing

\end{thebibliography}
\end{document}